\documentclass[11pt]{article}

\usepackage[preprint]{acl}

\usepackage{times}
\usepackage{latexsym}

\usepackage[T1]{fontenc}

\usepackage[utf8]{inputenc}

\usepackage{microtype}

\usepackage{inconsolata}

\usepackage{graphicx}
\usepackage{booktabs}
\usepackage{multirow}
\usepackage{amsmath}

\title{DeciderGraph: Efficient Execution of Multi-step Agentic Tasks with Decision Models and Procedural Graphs}

\author{
  Hannah Sansford, Peter A. Devine, Nick Ryan, Ben Sirb, Alex Chiocchi \\
  Interval \\
  \texttt{\{hannah, peter.devine, nick.ryan, ben, alex\}@ai-interval.com}
}

\begin{document}
\maketitle
\begin{abstract}
Many enterprise workflows apply the same procedure at scale, and at each juncture within a procedure, decisions are made about which path to follow. Large language model (LLM) agents generate text at every step, which can be costly, and recent methods that provide procedural guidance to the model increase cost further. Moreover, this guidance-based approach does not ensure that procedural steps are enforced. We introduce DeciderGraph, a framework which executes a given procedural graph with a small decision model. The graph determines which actions are permitted,
and the model acts as a classifier, choosing from the options specified for each question. 
Across two benchmarks, generative LLM baselines incur
9--170 times the inference cost per correct answer of DeciderGraph with the 9B-parameter Elephant-1. Additionally, we demonstrate that, depending on the workflow, LoRA adaptation of the decision model or selective escalation to a reasoning model can increase accuracy further, while keeping cost down.

\end{abstract}

\section{Introduction}

\begin{figure}[t]
    \centering
    \includegraphics[width=\columnwidth]
        {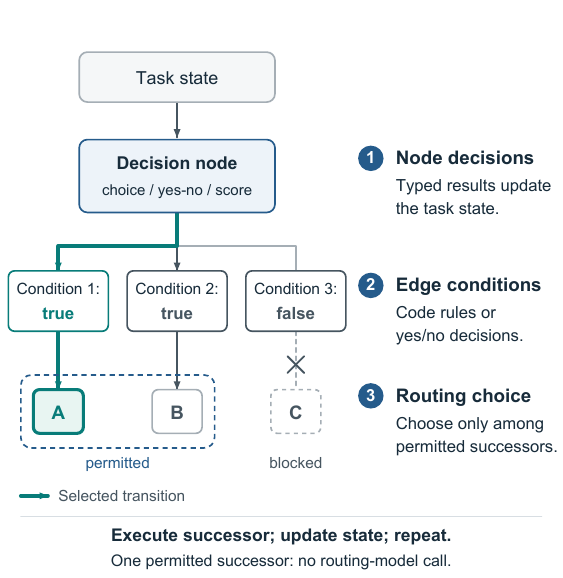}
    \caption{
        DeciderGraph uses decision models at three points:
        decision nodes, edge-condition evaluation, and routing
        among permitted successors. 
    }
    \label{fig:decidergraph}
\end{figure}

On long multi-step tasks, LLM agents can deviate from their goals, repeat unproductive actions, or act before they have gathered the information a step requires \citep{kwa2026measuring, zhou2024webarena, zhu2025knowagent, arike2025evaluating}. Repeatable enterprise workflows offer an opportunity to reduce the errors because many cases share the same procedural requirements. For example, a customer-service agent may need to verify that an order is eligible for a refund before granting it, while a manufacturing defect investigation may require reviewing specific records before submitting a diagnosis. Although individual cases require different judgments, they often share procedures for gathering information, checking prerequisites, and selecting permitted actions. Reusing this procedural structure across many cases motivates systems that combine case-specific decision-making with consistent execution, a clear record of the actions and decisions taken, and low per-case inference cost. Researchers at Google introduced procedural graphs to represent task procedures and their dependencies explicitly, improving performance across several agentic benchmarks \citep{lu2026procedural}. Their framework generates textual guidance from the graph at each decision step, which the agent then uses to select its next action. However, their efficiency analysis reports higher token usage
than the no-graph baseline, even when they reduce the number of solver steps. Moreover, the guidance is advisory and does not enforce adherence to the graph's transitions. These observations motivate an approach that constrains execution to the graph while reducing the cost of action selection.

Decision models, also termed \textit{System One} models, offer
a natural interface for this form of execution. Given an input
state and a question, they return probabilities over a specified answer space, such as a set of options or a yes/no outcome, without autoregressive text generation. TypeSafe AI introduced Jev as a System One model designed for fast, calibrated decisions \citep{almeida2026jev} and many others have since trained models with the same objective \citep{cloudflare2026clef, microsoft2026decision, perplexity2026decider}. These probabilistic outputs can be used to control execution without requiring an LLM to generate and then interpret textual guidance.

We introduce DeciderGraph (Figure~\ref{fig:decidergraph}), a framework which replaces per-step textual guidance with an executor that restricts execution to transitions permitted by the procedural graph. Decision models serve three roles: (1) nodes may perform typed decisions whose results update the task state, (2) edge conditions are evaluated by code where a rule is available, or by typed yes/no decisions otherwise, and (3) when multiple outgoing transitions are permitted, a typed choice selects among them. When only one transition is permitted, the executor follows it without a routing-model call.  
DeciderGraph also supports selective escalation to a generative reasoning
model, which can take over when a request falls outside the scope of the
procedure graph.

We evaluate DeciderGraph on simulated manufacturing defect tracing and retail customer service. On defect tracing, DeciderGraph with Elephant-1 and LoRA adapter improves accuracy 16-21 percentage points over the best generative model baseline and reduces model-call time from 31.3 to 2.8 seconds per case, leading to a huge 97\% reduction in cost per correct answer. 
On customer service, Elephant-1 with selective escalation matches the best baseline pass@1 score, while reducing the time per task from 165.1 to 8.6 seconds per case. In cost terms, the cheapest DeciderGraph arm is 90\% cheaper per correct answer than the cheapest baseline.

\section{Related Work}

\paragraph{Structured workflows and procedural memory.}
Prior work has used explicit workflows both to organise how agents carry out multi-step tasks and to capture procedures learned from experience. StateFlow \citep{wu2024stateflow} represents a task as a state machine. Each state defines operations that can invoke models or external tools, while heuristic rules or LLM decisions govern transitions between states. Agent Workflow Memory \citep{wang2024agent} learns reusable procedures from agent trajectories and supplies them to the agent on subsequent tasks. These workflows can be learned offline from training examples or accumulated online during interaction. DeciderGraph takes an expert-written procedure as its starting point, making workflow learning complementary to our approach. Like StateFlow, we separate the operations performed at a node from the rules governing transitions. When either requires model judgment, we express that judgment as a typed question that a small decision model can answer without generating text.

\paragraph{Procedural graphs.}
\citet{lu2026procedural} represent procedural knowledge as a directed graph whose edges encode transition conditions, guidance, and potential pitfalls. Their framework can refine either an expert-written graph or a minimal starting structure. A refiner uses execution trajectories and their scores to propose edits, retaining changes that preserve or improve validation performance and recording rejected proposals to discourage repeated edits. Their experiments show that this process can repair a flawed expert graph and learn an effective procedure from a minimal one. At execution time, the framework matches the agent's most recent action to a node and retrieves its outgoing neighbourhood up to two hops away, using the full graph if no match is found. A guidance model reads this graph context alongside the task and the three most recent action--observation steps, then suggests what the solver should do next and which errors to avoid. The solver remains free to act outside the suggested transitions. During graph execution, DeciderGraph permits only the transitions allowed
by the graph and uses a typed decision to select among them when several are available.

\paragraph{Selective computation and model cascades.} Model cascades aim to reduce inference cost by invoking more capable models only when an initial answer is judged insufficiently reliable. FrugalGPT \citep{chen2023frugalgpt} learns which models to consult, in what order, and when to accept their answers while staying within a cost budget. A separate trained model estimates the reliability of each answer to determine whether another model should be consulted. \citet{yue2024large} investigate cascades for reasoning tasks, where a cheaper model first attempts a question and consistency across sampled answers determines whether to escalate to a stronger model. \citet{dekoninck2025unified} unify routing and cascading in a framework that weighs estimated answer quality against the cost of consulting another model. 
The cascades above use estimated answer quality to decide whether to
consult another model. DeciderGraph uses a decision model to assess the request with respect to the scope of the
procedure graph to decide when a reasoning model should take over the
workflow (Section~\ref{sec:escalation}).

\section{DeciderGraph}
\label{sec:decidergraph}

We target repeatable enterprise workflows, where domain expertise and representative development cases can be used to construct and refine a procedural graph before deployment. Reusing this graph across many cases can amortize its up-front development cost. We therefore assume that a procedural graph can be provided and focus on efficient execution.

DeciderGraph takes a procedural graph and an initial task state as input. Execution alternates between performing node operations, evaluating transition conditions, and selecting among permitted
successors. Figure~\ref{fig:decidergraph} illustrates these components.

\subsection{Graph representation and execution state}

We represent a procedure as a directed graph $G=(V,E)$, with
designated start and terminal nodes. Nodes represent tool operations, typed decisions, user-facing responses, or branching points that connect different procedural paths.
Edges specify possible transitions and may carry conditions
that determine when those transitions are permitted. The graph
remains fixed during an execution.

The executor keeps track of the current node and maintains a task state $s_t$ containing the available observations, earlier decisions, and a record of actions already taken. When the executor calls the decision model, it sends the questions together with a structured representation of the task state at that step. The executor updates the state with tool results and node outputs before the next decision.

\subsection{Typed node execution}

A decision node poses one or more questions, each with a specified output type: a yes/no answer, a choice from a list of options, or a score on a predefined scale. The executor stores the model's answers and their associated probabilities in the task state. Subsequent steps can use these values to evaluate transition conditions, select the next operation, or populate tool arguments. 

\begin{figure}[t]
  \centering
  \includegraphics[width=\columnwidth]{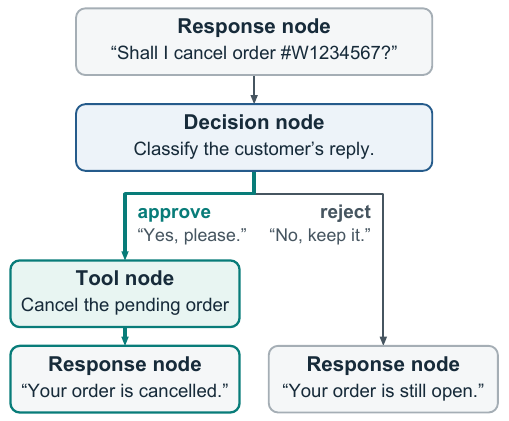}
  \caption{Illustration of the different node types at play in a customer-service cancellation request. Bold edge labels show the decision node's options and which edges each option enables. Dialogue is illustrative of what would lead to either decision.}
  \label{fig:retail-node-types}
\end{figure}

Tool nodes perform operations and store their results, while response nodes send messages to the user. Figure~\ref{fig:retail-node-types} illustrates how these nodes work together. When a customer is asked to confirm the cancellation of a pending order, a decision node classifies their reply. If the customer approves, the executor calls the cancellation tool and a response node reports the result. If the customer declines, the executor proceeds directly to a response confirming that the order remains open.

\subsection{Edge-condition evaluation}

Before selecting a successor, the executor evaluates the relevant outgoing edge conditions. If a code rule has been defined for a condition, the executor uses that rule to determine whether the edge is enabled. Otherwise, the condition can be evaluated through a typed yes/no query to the decision model. Let $p_e(s_t)$ denote the predicted probability that the condition on edge $e$ holds in state $s_t$. The edge is enabled when
\begin{equation}
    p_e(s_t) \geq \tau_e,
\end{equation}
where $\tau_e$ is a configurable threshold, with a default value of $0.5$. Unconditional edges are enabled without a model query.

\subsection{Constrained routing and execution}

The executor constructs a permitted set $\mathcal{A}_t$ of the next executable steps reachable through enabled edges. If $|\mathcal{A}_t|=1$, it selects the sole permitted successor without a routing-model call. If $|\mathcal{A}_t|>1$, it submits a typed choice request whose options are exactly $\mathcal{A}_t$. The request includes the current task state, descriptions of the candidate nodes, and relevant edge annotations containing procedural guidance or cautions. These annotations provide routing context without a separate guidance-generation call at each step.
The executor performs the selected operation and updates the task state with its result. This process repeats until the task is complete, no next step is permitted, or the execution budget is exhausted. In the latter two cases, a task-specific policy determines how to proceed. For example, a customer-service application could transfer the case to a human, ending the automated interaction.

For each routing step, the executor records the evaluated conditions, permitted candidates, selected action, and any model probabilities. These records allow the execution path and individual routing decisions to be reviewed.

\subsection{Selective reasoning-model escalation}
\label{sec:escalation}

Procedure graphs are best suited to workflows  whose steps and decision
points can be specified in advance.
In a more open-ended interaction,
the appropriate course of action may depend on requests that a user introduces along the way. Even when the graph supports each requested action individually, it may lack a path that carries them out in the
order or under the conditions the user requires. For these more unpredictable workflows, DeciderGraph provides
the option to enable selective escalation, allowing the executor to leave the graph and transfer control to a reasoning model.
With escalation enabled, at every user request, the decision model is asked an additional yes/no question judging whether the request is routine work and falls within the scope of the graph. The executor escalates if the score for ``yes'' falls below a chosen threshold.
On escalation, the reasoning model receives the interaction history and continues as a free agent.

\providecommand{\todo}[1]{\textcolor{red}{[TODO: #1]}}
\section{Experimental setup}
\label{sec:setup}

We evaluate DeciderGraph on two tasks: defect tracing in a simulated manufacturing plant, and customer
service in $\tau^2$-bench retail~\citep{barres2025tau}. For each task we write one procedural graph and DeciderGraph executes
it with Elephant-1 or Mammoth-1 \citep{baseten2026mammoth} as the decision model. We compare against agents built on DeepSeek-V4-Flash-0731 \citep{deepseekai2026deepseekv4} (referred to as DS4 Flash throughout), which use the same tools and, where the method allows, the same graph.

\subsection{Benchmarks}

\paragraph{Defect tracing.}
The benchmark simulates a plastic injection-moulding plant. Each \emph{world} is generated independently from its own random
seed: a plant configuration (machines, moulds, dryers, gauges and how they are connected) and one year of production
with its own faults.
Defects arise from randomly generated latent processes such as mould wear, resin moisture, supplier lots, machine
drift and operator deviations. The gold root cause of a defect is the process whose removal would make it disappear,
computed from the latent state rather than from the records. The investigator can read up to 16 kinds of record (process data, material and equipment records,
maintenance and inspection logs, among others), each once, and is told to stop when the
evidence is sufficient. It then answers two questions: 
\begin{itemize}
    \item the root cause (one of ten cause families or \emph{no assignable cause}),
    \item the responsible entity, chosen from every entity in the case's records or \emph{none}: 8--21 candidates per case, 11.7 on average.
\end{itemize}

Cases are split by world: five worlds are used for training (1,120 cases), three for validation (411 cases) and two for testing (461 cases). The test worlds are therefore new plants of the same kind: they have the same kinds of equipment, records and causes as the training worlds, but their own configurations and faults.

\paragraph{Customer service.}
We use the retail domain of $\tau^2$-bench (v1.0.0) with its standard split of 74 training and 40 test tasks. A simulated user (an LLM given the task's scenario) brings a request, and the agent must resolve it with the domain's 16 tools within the retail policy, for example canceling or modifying orders, returns and exchanges. The task reward is 1 if the final database state
and the required statements match the task's annotation, and 0 otherwise. Every system runs each test task 4 times (160 conversations) with the default limit of 200 steps. For every system, DS4 Flash plays the simulated user and judges the natural-language assertions.

\subsection{DeciderGraph configuration}

\paragraph{Decision models.}
We use Elephant-1, a 9B-parameter decision model fine-tuned from Qwen3.5-9B, and its larger sibling Mammoth-1, a 27B-parameter decision model fine-tuned from Qwen3.5-27B \citep{baseten2026mammoth}. 
For each question, candidate answers are assigned token labels, and their probabilities are obtained by applying a softmax over the corresponding language-model-head logits at the answer position. This produces a distribution over the candidate answers without autoregressive text generation. The state snapshot is encoded once and its cached representation is reused across questions within the same request.

\paragraph{Defect-tracing graph.}
We constructed the graph from a hand-written investigation procedure and a checklist for handling manufacturing defects. In development cases, agents often submitted a diagnosis before checking related production runs. We therefore revised the graph so that agents review those records before they can choose to submit.
The graph has 20 nodes and 60 edges: one tool node per read tool, a review node, a submit node, and the start and terminal nodes. Every edge condition has a code rule, so the model never evaluates a condition. The execution budget of 18 steps is enough to read every record once; when it runs out, the task policy submits. At the end, one request asks the root-cause and entity questions together. This graph has no escalation to a reasoning model.

\paragraph{Customer-service graph.}
We constructed the graph by translating the published $\tau^2$-bench retail policy \citep{barres2025tau} into tool operations and conditions governing when each operation is permitted. We then refined the graph by hand, reviewing failed conversations on the training split to identify where revisions were needed.
The graph has 42 nodes and 105 edges: 14 tool nodes and 15 response nodes; 5 decision nodes (read the message, plan the orders, plan the action, classify the product, classify the question); 5 branching nodes, and the start and terminal nodes.
All 45 distinct edge conditions have code rules. Escalation to a reasoning model (Section 3.5) is optional, and uses DS4 Flash. At each user request, we ask the decision model whether the request is routine and, since the training set is too small to reliably fit the escalation threshold, we choose to set it to a conservative value of 0.55.

\paragraph{Serving.} Each decision model runs on one NVIDIA RTX PRO 6000 Blackwell GPU (96\,GB). For defect tracing, both run in BF16 in their reference PyTorch runtime. A $\tau^2$-bench task makes many more decision calls than a
defect-tracing case (about 14 against 4), so for $\tau^2$-bench both run in vLLM with NVFP4 weights in their MLP layers, calibrated on $\tau^2$-bench training requests. Appendix~\ref{app:nvfp4} describes the quantization and its effect on answer probabilities, latency and task success.

\paragraph{LoRA adaptation.}
We also evaluate DeciderGraph with task-specific LoRA adaptation \citep{hu2021lora} of Elephant-1 and Mammoth-1  for defect tracing. The adapter is trained on the final root-cause and entity questions and is used only for that question.  Appendix~\ref{app:lora} details the training data, optimization settings, and checkpoint selection. 
For customer service, the training set is not large enough for LoRA training.

\subsection{Baselines}

All baselines use DeepSeek-V4-Flash-0731, a mixture-of-experts model with 284B total parameters and 13B active per token \citep{deepseekai2026deepseekv4}. We enable thinking by default and set the temperature to zero. Each baseline uses the same tools and step budget as DeciderGraph.

\paragraph{Free agent.}
DS4 Flash calls the benchmark's tools directly, one tool per step, with no graph. For customer service this is
$\tau^2$-bench's own tool-calling agent. For defect tracing, the agent is required to submit its answer at its last
step. Calls are limited to 8,192 output tokens, a limit that is never reached.

\paragraph{Graph agent.}
DS4 Flash replaces the decision model to make the decisions in the graph used by DeciderGraph, with everything else unchanged. It answers each typed question by choosing one of the candidate answers after reasoning. The graph agent returns a single answer rather than probabilities and there is no option to escalate. Each call may produce up to 8,192 tokens, and if no answer can be parsed the call is retried once with thinking off.

\paragraph{Procedural Graphs (PG).}
We compare with the Procedural Graph approach in \citet{lu2026procedural}, using an independent open-source reimplementation\footnote{\texttt{proceduralgraph} v0.3.2, \url{https://github.com/vikm2o/proceduralgraph}}. At each step, DS4 Flash generates textual guidance from the neighborhood of the procedure graph around the agent’s last action. This guidance is passed to a ReAct solver \citep{yao2022react}, which then takes one action, so each step makes two DS4 Flash calls. The guidance and solver calls may each produce up to 8,192 tokens, and the refiner (below) is capped at 16,384 tokens. A call that returns an empty answer with thinking on is retried once with thinking off. 
We evaluate two versions of PG:
\begin{enumerate}
  \item \emph{PG, initial.} PG is given our procedure graph, converted to its format. 
  \item \emph{PG, evolved.} Starting from our graph, PG performs five rounds of refinement using training trajectories. Proposed updates are retained when they match or improve the current graph's validation score. Appendix~\ref{app:pg-evolution} gives further details of the evolution.
\end{enumerate}

\subsection{Metrics and measurement}

\paragraph{Accuracy.}
For defect tracing we report cause and entity accuracy over the 461 test cases. The cause answer is right if it is any of the case's acceptable causes, and the entity answer is right if it names an acceptable entity, or \emph{none} on a case with no assignable cause. Errors are $\pm$ one binomial standard error over cases. For $\tau^2$-bench, we compute each task’s success rate over four trials and report pass@1 as the mean of these rates across the 40 test tasks, with error bars showing $\pm1$ standard error of this mean.

\paragraph{Time and model calls.}
We measure cost in separate runs, handling one case at a time, using 30 and 20 fixed test cases for defect tracing and $\tau^2$-bench, respectively.
We report cumulative model-call latency per case, including all calls made by the agent, but excluding calls made by the user simulator and evaluation judge. We also report the one-off wall-clock time of adaptation: LoRA training and checkpoint selection on one RTX PRO 6000, and PG's graph evolution on DS4 Flash.

\paragraph{Cost of correct answer (CoCA).}
We estimate monetary inference cost by multiplying each model's cumulative call latency by the hourly rental price of its serving configuration, then summing across models. CoCA is the mean inference
cost per case divided by the mean number of correct answers per case. For defect tracing, cause and entity answers are scored separately, so each case contributes zero, one, or two correct answers. For
customer service, each successful conversation contributes one correct outcome. Costs include unsuccessful attempts, guidance calls, and reasoning-model escalation. 

\begin{table}[t]
  \centering
  \small
  \renewcommand{\arraystretch}{1.2}
  \setlength{\tabcolsep}{4pt}
  \begin{tabular}{lclr}
    \hline
    Model & GPUs $\times$ VRAM & G4 instance & \$/hour \\
    \hline
    Elephant-1 & $1 \times 96$\,GB & \texttt{g4-standard-48} & 4.500 \\
    Mammoth-1 & $1 \times 96$\,GB & \texttt{g4-standard-48} & 4.500 \\
    DS4 Flash & $2 \times 96$\,GB & \texttt{g4-standard-96} & 9.000 \\
    \hline
  \end{tabular}
  \caption{Reference rental prices used to estimate CoCA. GPU allocations specify the number of NVIDIA RTX PRO 6000 Blackwell GPUs and VRAM per GPU. Prices are shown rounded; calculations use the unrounded rates.}
  \label{tab:inference-pricing}
\end{table}

We use Google Cloud G4 on-demand prices for Iowa, accessed on 30 November 2026, including the associated CPU and memory allocation (Table~\ref{tab:inference-pricing}).\footnote{
\url{https://cloud.google.com/products/compute/pricing/accelerator-optimized}} Elephant-1 and Mammoth-1 each use one full RTX PRO 6000 Blackwell GPU; DS4 Flash uses two.
Although Elephant-1 fits within a 48\,GB GPU allocation, we use one full GPU for both decision models to compare their latency under the same GPU allocation. Elephant-1's lower memory requirements may nevertheless offer greater deployment
flexibility for businesses operating their own hardware, including deployment on GPUs with less memory or sharing a GPU with other workloads.

Escalation calls are charged at the DS4 Flash rate, separately from Elephant-1 calls. We charge only model-call intervals, excluding idle hosting time, user-simulator and evaluation-judge calls, and one-off adaptation. CoCA therefore approximates inference
cost rather than total deployment expenditure.

\section{Results}
\label{sec:results}

\begin{table*}[h]
  \centering
  \begin{tabular}{llccccc}
    \toprule
    & & Cause & Entity & Time per & Model calls & CoCA $\times 10^{3}$ $\downarrow$ \\
    & & acc. (\%) & acc. (\%) & case (s) & per case & (\$/correct) \\
    \midrule
    \multirow{4}{*}{DeciderGraph}
      & Elephant-1
      & 54.0 {\scriptsize $\pm$2.3}
      & 52.9 {\scriptsize $\pm$2.3}
      & \multirow{2}{*}{\textbf{2.8}}
      & \multirow{2}{*}{4.0}
      & 3.27 \\

      & + LoRA
      & 70.5 {\scriptsize $\pm$2.1}
      & 65.9 {\scriptsize $\pm$2.2}
      & &
      & \textbf{2.57} \\

      & Mammoth-1
      & 55.7 {\scriptsize $\pm$2.3}
      & 45.6 {\scriptsize $\pm$2.3}
      & \multirow{2}{*}{5.6}
      & \multirow{2}{*}{2.9}
      & 6.91 \\

      & + LoRA
      & \textbf{73.1} {\scriptsize $\pm$2.1}
      & \textbf{69.6} {\scriptsize $\pm$2.1}
      & &
      & 4.91 \\

    \midrule
    \multirow{4}{*}{DS4-Flash}
      & Free agent
      & 44.0 {\scriptsize $\pm$2.3}
      & 38.8 {\scriptsize $\pm$2.3}
      & 48.6 & 11.9 & 146.74 \\

      & Graph agent
      & 49.0 {\scriptsize $\pm$2.3}
      & 45.1 {\scriptsize $\pm$2.3}
      & 31.3 & 4.3 & 83.15 \\

      & PG, initial
      & 43.8 {\scriptsize $\pm$2.3}
      & 43.0 {\scriptsize $\pm$2.3}
      & 193.1 & 21.1 & 556.15 \\

      & PG, evolved
      & 47.5 {\scriptsize $\pm$2.3}
      & 49.9 {\scriptsize $\pm$2.3}
      & 164.2 & 20.2 & 421.45 \\
    \bottomrule
  \end{tabular}
    \caption{Defect tracing on the 461 test cases. Accuracy is $\pm$ one standard error over cases; time and model calls are means over the 30 timing cases; CoCA is multiplied by $10^{3}$. LoRA changes only the final question, so it shares its base model's time and calls.}
  \label{tab:defect}
\end{table*}

\begin{figure*}[h]
  \centering
  \includegraphics[width=\textwidth]{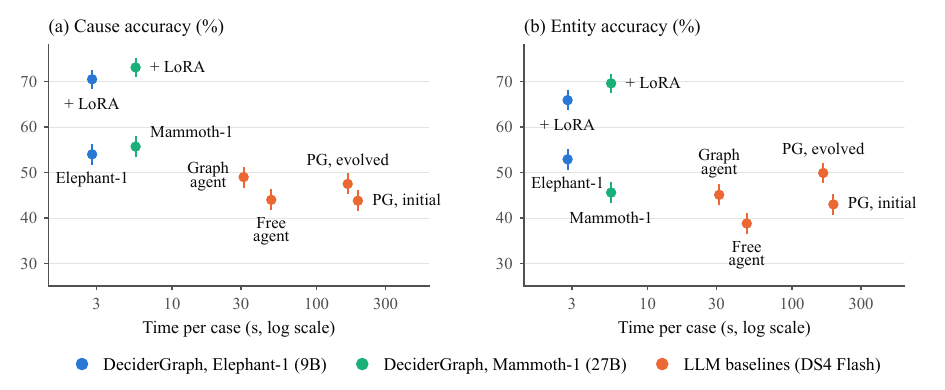}
  \caption{Defect tracing on the 461 test cases: (a) cause accuracy and (b) entity accuracy, against mean time per case on a logarithmic axis. Error bars are $\pm$ one binomial
    standard error over cases, $\sqrt{p(1-p)/n}$. PG is Procedural Graphs \citep{lu2026procedural} on our graph; Evolved PG is after five rounds of its graph evolution. Times are from the same 30 cases, run live one at a time.}
  \label{fig:defect}
\end{figure*}

\begin{figure}[h]
  \centering
  \includegraphics[width=\columnwidth]{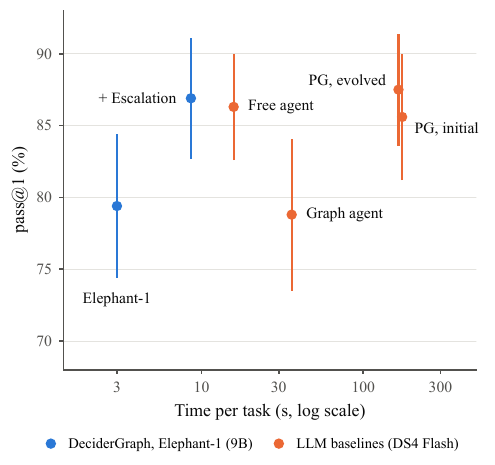}
  \caption{Customer service ($\tau^2$-bench retail, test split): pass@1 against time per task
    (log scale). Bars show $\pm$ standard error over the 40 test tasks. Mammoth-1 is omitted for clarity; see Table~\ref{tab:tau-retail}.}
  \label{fig:tau}
\end{figure}

Tables~\ref{tab:defect} and~\ref{tab:tau-retail} report task performance, cumulative model-call time, number of model calls, and cost per correct answer for defect tracing and customer service, respectively. Accompanying these tables, Figures \ref{fig:defect} and~\ref{fig:tau} plot task performance against model-call time.

\begin{table*}[h]
  \centering
  \begin{tabular}{llcccc}
    \toprule
    & & pass@1 (\%) & Time per & Model calls & CoCA $\times 10^{3}$ $\downarrow$ \\
    & & & task (s) & per task & (\$/correct) \\
    \midrule
    \multirow{4}{*}{DeciderGraph}
      & Elephant-1
      & 79.4 {\scriptsize $\pm$5.0}
      & \textbf{3.0} & 14.3 & \textbf{4.80} \\

      & + Escalation
      & \textbf{86.9} {\scriptsize $\pm$4.2}
      & 8.6 {\scriptsize (7.7)} & 9.2 {\scriptsize (4.4)}& 23.35 \\

      & Mammoth-1
      & 78.1 {\scriptsize $\pm$5.6}
      & 10.4 & 13.7 & 16.63 \\

        & + Escalation
    & 86.3 {\scriptsize $\pm$3.8}
    & 11.0 {\scriptsize (6.2)} & 9.9 {\scriptsize (3.5)} & 24.93 \\

    \midrule
    \multirow{4}{*}{DS4-Flash}
      & Free agent
      & 86.3 {\scriptsize $\pm$3.7}
      & 15.8 & 10.6 & 45.83 \\

      & Graph agent, our graph
      & 78.8 {\scriptsize $\pm$5.3}
      & 36.1 & 14.4 & 114.73 \\

      & PG, initial
      & 85.6 {\scriptsize $\pm$4.4}
      & 173.9 & 23.5 & 507.71 \\

      & PG, evolved
      & \textbf{87.5} {\scriptsize $\pm$3.9}
      & 165.1 & 23.0 & 471.57 \\
    \bottomrule
  \end{tabular}
  \caption{Customer service ($\tau^2$-bench retail, test split). pass@1 is the mean
  reward over 4 trials per task, $\pm$ standard error over the 40 tasks, with bolded values within 1 point of the best score. Time and model calls are per task over 20 test tasks, counting the agent's own calls only; DS4 Flash escalation calls and escalation time are shown in brackets. CoCA uses the prices in Table~\ref{tab:inference-pricing}.
  }
  \label{tab:tau-retail}
\end{table*}

\subsection{Defect-tracing}

\paragraph{Same graph, different model.}
The graph agent and DeciderGraph run the same graph and differ only in the model that answers the typed questions. Replacing DS4 Flash with Elephant-1 raises cause accuracy 5 points and entity accuracy 7.8 points, while time per case falls from 31.3\,s to 2.8\,s. Without adaptation, Elephant-1 is above every DS4 Flash baseline on both questions, and the larger Mammoth-1 is marginally above Elephant-1 on cause and below it on
entity. The two decision models fail differently: Elephant-1 often abstains, answering \emph{none} on
cases that have a cause, whereas Mammoth-1 rarely answers \emph{none}, even when it is right. Since 38\% of test cases
have no assignable cause, and their correct entity is \emph{none}, this costs Mammoth-1 entity accuracy. Mammoth-1
makes fewer calls (2.9 per case against 4.0), but each takes nearly three times as long, so a case takes twice as long overall.

\paragraph{Baselines.}
The graph helps DS4 Flash; the graph agent is more accurate than the free agent (+5 points on cause,
+6.3 points on entity) and faster, because code rules decide most transitions (it makes 4.3 calls per case
against 11.9). PG on our graph is no more accurate than the free agent on cause and is the slowest system, at 193.1\,s and 21.1 calls per case. Five rounds of PG evolution (10.0\,h) raises its accuracy +3.7 points on cause and +6.9 points on entity, which still leaves it below unadapted Elephant-1.

\paragraph{LoRA adaptation.}
Adapting the decision model gives the largest gains in Table~\ref{tab:defect}. With LoRA, Elephant-1 improves +16.5 and +13.0 points on cause and entity accuracy, respectively, and Mammoth-1 improves +17.4 and +24.0, making it the most accurate system overall.
The adapter answers only the final question, so time and calls per case are unchanged. Training Elephant-1's adapter and selecting its checkpoint took 7.2\,h, less than PG's evolution (10.0h), and for Mammoth-1 it took 23.0\,h.

\paragraph{Cost.}
DeciderGraph with Elephant-1 takes 2.8\,s per case, 10-70$\times$ less than the DS4 Flash baselines. Elephant-1 with LoRA has the
lowest cost per correct answer, \$2.57 per thousand: 32$\times$ lower than the cheapest baseline (the graph agent,
\$83.15) and 216$\times$ lower than the most expensive (PG, initial, \$556.15). Mammoth-1 with LoRA buys its extra 2.6--3.7 points at about 2$\times$ the cost per correct answer and 3$\times$ the training cost.

\subsection{Customer service}
\label{sec:customer-service}

\paragraph{Same graph, different model.}
When execution is confined to the same retail procedure graph,
Elephant-1, Mammoth-1 and the DS4 Flash graph agent achieve similar
pass@1 scores: 79.4\%, 78.1\% and 78.8\%, respectively
(Table~\ref{tab:tau-retail}). The choice of model has a much larger effect
on cost. Elephant-1 takes 3.0\,s per task, compared with 36.1\,s for DS4 Flash. Their estimated costs
per thousand successful conversations are \$4.80 and \$114.73,
respectively.

\paragraph{Baselines.}
The free agent and PG score similarly on this benchmark, with the evolved PG achieving the highest pass@1 at 87.5\%. The five rounds of evolution took 5.3\,h, accepting a single update, on a tie, and raising the pass@1 score by 1.9 points over the initial graph. The major difference between the graph agent and PG (initial) is that PG is not constrained to the graph, and only uses it as guidance. Thus, the gap between the two, and the
fact that Elephant-1, Mammoth-1 and DS4 Flash score approximately the same, suggests that our graph may be the limiting
factor. This is not unexpected in customer service, where users can make requests and replies that a fixed graph with
pre-written responses does not anticipate. Such is the reason that we allowed for selective escalation to a reasoning model on this type of workflow. For deployment, if one does not wish to enable escalation,
our results suggest building the graph from comprehensive development cases that cover both common requests and less frequent variations.
Importantly, DeciderGraph without escalation remains far cheaper than all baselines. The free agent takes 5.3$\times$ longer per task than DeciderGraph with Elephant-1 and costs 9.5$\times$ as much per success. PG is the slowest system (165--174\,s and 23
calls per task) and costs about 100$\times$ as much per success. 

\paragraph{Selective escalation.}
With escalation enabled, Elephant-1 passes 86.9\% of conversations, which is within 1 point of the best score (87.5\% on PG, evolved). At the pre-chosen escalation threshold of 0.55, Elephant-1 escalated 78\% of conversations and Mammoth-1 escalated 54\%, leading to an average of 4.4 and 3.5 DS4 Flash calls per conversation, respectively. Despite this high proportion of conversations that end in escalation, DeciderGraph still handles the conversation until the point of escalation, meaning far fewer DS4 Flash calls are required than the free agent, on average. This reduces the time per task by almost half, from 15.8\,s with the free agent to 8.6\,s with Elephant-1 and escalation. Likewise, it reduces estimated cost per
successful conversation by 49\%, compared with the free agent, while achieving a marginally higher pass@1.

\subsection{Discussion}

Across both benchmarks, DeciderGraph with Elephant-1 reduced cumulative model-call time over all DS4 Flash baselines by more than 90\%, and achieves the lowest CoCA by a considerable margin.
In defect tracing, even unadapted Elephant-1 outperformed every DS4 Flash baseline on both diagnostic questions.
Applying LoRA only to the final diagnosis improved accuracy further, showing that the model could make better use of the evidence already collected.
On customer service, Elephant-1, Mammoth-1 and DS4 Flash achieved similar success rates when constrained to the same graph, suggesting that in some workflows the procedure itself can limit performance. Allowing for selective escalation can mitigate that limitation, allowing us to retain the cost and time savings of DeciderGraph where possible, without sacrificing on task success rate. 
These findings have implications for the practical implementation of DeciderGraph on new workflows. On inspection of DeciderGraph failures, if the
graph often offers an appropriate action and the model chooses poorly, the
decision provides a candidate for LoRA adaptation. If the required action
or sequence is often absent, escalation provides a way to handle less predictable requests.

\section{Limitations}

\paragraph{Cost of developing the graph.} DeciderGraph assumes that a domain expert can specify the procedure before deployment. We developed both graphs using their respective training splits, but did not measure the time spent writing, testing, and revising them. CoCA therefore captures only part of the cost of adopting the approach. For a repeatable workflow, whether the per-case inference savings recover the initial investment depends on how often the procedure runs and how much maintenance it requires as policies or tools change.

\paragraph{Scope of the evaluation.} We evaluated one graph in each of two domains. In defect tracing, the simulator supplies the root-cause and entity labels used for LoRA adaptation. Applying the same method to production data would require reliable diagnoses from past investigations or expert review. The retail evaluation covers 40 test tasks, with standard errors of roughly 4--6 percentage points, which limits the conclusions we can draw from small differences in task success. Both decision models belong to the same family, and all baselines use DS4 Flash. Finally, CoCA uses model-call times measured one case at a time; batching requests under concurrent load could change the relative costs.

\section{Future Work}

In our experiments, applying the graph evolution procedure of \citet{lu2026procedural} to our expert-written graphs improved both root-cause and entity accuracy on defect tracing and yielded a smaller gain in retail task success. This  motivates a graph evolver designed specifically for DeciderGraph in future work. DeciderGraph is particularly well suited to this approach because its execution records show which conditions were evaluated, which actions were available, and which action was taken, helping to locate the step at which a procedure
failed. Escalations provide a further source of evidence for graph edits:
if the reasoning model repeatedly resolves similar requests by taking
the same sequence of actions, that sequence is a candidate for inclusion
in the graph. DeciderGraph's low
inference cost per case makes it practical to test proposed edits across
many held-out development cases, checking whether each revision resolves
the targeted failures while preserving performance on cases the graph
already handles.

\section{Conclusion}

We introduced DeciderGraph, a framework for executing multi-step agentic tasks using a procedural graph with a decision model.
On manufacturing defect tracing, the 9B-parameter Elephant-1 outperformed every generative
baseline on both diagnostic questions. Adapting it on the final
diagnosis questions improved accuracy further without adding inference time.
On retail customer service, DeciderGraph with Elephant-1 gave the lowest
estimated cost per successful conversation. Enabling selective escalation increased pass@1 by 7.5 points, making it level with the best generative-model baseline, at 49\% lower estimated cost per success.

These results suggest that, for repeatable workflows, a small decision model can execute the procedure at a fraction of the cost of a generative LLM. We identify two key aspects that impact accuracy: how well the decision model is adapted to the task, and how completely the graph covers the cases it will meet. LoRA adaptation targets the first, and selective escalation to a reasoning model targets the second.

\section*{Contributions}
Hannah Sansford was the lead researcher on this project, having co-created the concept, designed and run the experiments and evaluations, and written this paper. Peter A. Devine, Nick Ryan and Ben Sirb consulted
on this work, gave input to research direction, and reviewed drafts of this paper before release. Alex Chiocchi supervised this work, co-created the concept, consulted on its direction, and also reviewed this paper before release.

\bibliography{custom}

\appendix

\providecommand{\todo}[1]{\textcolor{red}{[TODO: #1]}}

\section{Serving the Decision Models in NVFP4}
\label{app:nvfp4}

In the $\tau^2$-bench experiments, Elephant-1 (with and without LoRA) and Mammoth-1 are served with 4-bit NVFP4
weights and activations in their MLP layers; in the defect-tracing experiments, both are served in BF16. This
appendix describes the quantization and measures how it changes Elephant-1's answer probabilities, latency and task
success against the BF16 model. Mammoth-1 is quantized with the same recipe.

\paragraph{Quantization.} We apply post-training quantization with NVIDIA Model Optimizer (v0.47.1). Only the MLP
projections are quantized: the gate, up and down projections of all 32 layers of Elephant-1 (96 linear layers), with
NVFP4 weights and activations (W4A4) and static per-block weight scales. Attention, the recurrent (Gated DeltaNet)
projections and the readout head are left unquantized. Quantization scales are set by a local-Hessian scale search,
which uses activation statistics to approximate each layer's output error. The activations come from 1,536
calibration requests: recorded Elephant-1 inputs (a conversation and order state together with the typed questions to answer) taken from $\tau^2$-bench \emph{train}-split conversations. They are stratified by question family, input
length and whether several orders are in play, and are replayed through Elephant-1's own decision path, including its
block-bidirectional attention mask and option readout. The calibration requests carry no labels and no weights are
fine-tuned. Building the checkpoint takes 45 minutes on one GPU. We chose this recipe from six candidates (max, MSE
and local-Hessian scale estimation, each with 256 or 1,536 calibration requests). It had the lowest mean probability
shift on 400 held-out train-split requests, among the candidates whose top-answer agreement and mean total variation
were no worse than those of our first NVFP4 checkpoint. 

\begin{table*}[t]
\centering
\small
\begin{tabular}{llrrrr}
\toprule
Model & Served model & Same top answer & Mean shift & P99 shift & Max shift \\
\midrule
Elephant-1 & vLLM, BF16  & 99.8\% & 0.2 & 1.8  & 4.5  \\
Elephant-1 & vLLM, NVFP4 & 98.8\% & 1.6 & 17   & 29.2 \\
Mammoth-1  & vLLM, NVFP4 & 99.2\% & 1.1 & 12.6 & 34.5 \\
\bottomrule
\end{tabular}
\caption{Agreement of each decision model's answer probabilities with its BF16 reference runtime, on $\tau^2$-bench
train-split requests held out from calibration. Shifts are in percentage points: for each question, the largest
absolute change in any option's probability. }
\label{tab:nvfp4-agreement}
\end{table*}

\paragraph{Serving.} The BF16 model runs in Elephant-1's reference PyTorch runtime. The NVFP4 checkpoint runs in
vLLM, extended with Elephant-1's block attention mask and option-probability interface; on the Blackwell GPU, its
quantized MLP layers run natively in FP4. Its weights take 10.3\,GiB of GPU memory, against 16.7\,GiB in BF16.

\paragraph{Effect on answer probabilities.} Table~\ref{tab:nvfp4-agreement} compares each model's answer
probabilities under NVFP4 with those of its BF16 reference runtime, on train-split requests held out from
calibration. For each question, the \emph{shift} is the largest absolute change in any option's probability.
Changing the runtime alone (vLLM in BF16) barely moves Elephant-1's probabilities. Under NVFP4, both models keep the
top answer on about 99\% of questions, with a mean shift under 2 percentage points. The tail is wider: for
Elephant-1, one question in a hundred moves by about 17 points or more. 

\paragraph{Effect on latency.} Table~\ref{tab:nvfp4-latency} compares the BF16 model in its reference runtime with
the NVFP4 model in vLLM. We ran the same graph (an earlier version than in Section~\ref{sec:results}) on the 40 test
tasks $\times$ 4 trials, once with each configuration: same seed, one conversation at a time, on the same GPU. Both
runs make 13.8 Elephant-1 calls per conversation. The decision-model time per conversation falls from 6.6\,s to
2.7\,s (482\,ms against 197\,ms per call), a 2.4-fold speed-up that combines the change of runtime and the
quantization.

\paragraph{Effect on task success.} In the same pair of runs, NVFP4 scores 75.6\% pass@1 against 77.5\% for BF16
(Table~\ref{tab:nvfp4-latency}), a difference well within either run's standard error (5.6 and 6.2 points). We
therefore attribute no accuracy change to quantization.

\begin{table}[t]
\centering
\small
\begin{tabular}{lrr}
\toprule
 & BF16 & NVFP4 \\
\midrule
Time per call (ms)        & 482  & 197  \\
Elephant-1 time (s)       & 6.6  & 2.7  \\
pass@1 (\%)               & 77.5 {\scriptsize$\pm$5.6} & 75.6 {\scriptsize$\pm$6.2} \\
\bottomrule
\end{tabular}
\caption{Elephant-1 in BF16 (reference PyTorch runtime) and in NVFP4 (vLLM) on the $\tau^2$-bench retail test split
(40 tasks $\times$ 4 trials), one conversation at a time on one RTX PRO 6000 Blackwell GPU. Times count only Elephant-1's calls, excluding DS4 Flash escalation calls and the
simulated user.}
\label{tab:nvfp4-latency}
\end{table}

\section{Task-Specific Adaptation}
\label{app:adaptation}

This appendix describes two forms of adaptation using development data: LoRA fine-tuning of the decision model in
DeciderGraph, and graph refinement for the \emph{PG, evolved} baseline.

\subsection{LoRA Adaptation}
\label{app:lora}
 We train a rank-16 LoRA adapter ($\alpha = 128$, no dropout) on the gate, up and
down projections of every layer of the decision model, keeping the base weights frozen. Training uses cross-entropy
over the option logits under the same attention mask used for serving. We optimize with AdamW at a learning rate of
$5 \times 10^{-5}$, using 64 examples per update and a five-step warmup.

For Elephant-1, the training data comprise 2,162 final-question examples (root cause and
entity) from 1,082 investigations in the training worlds. We retain both initially correct and initially incorrect
predictions, excluding cases where the decisive evidence was never read. Training runs for 99 updates (three epochs),
and we select the checkpoint after 70 updates by accuracy on 783 examples from the validation worlds. Mammoth-1's
adapter is trained in the same way on 2,154 examples from its own investigations in the training worlds. Of the
checkpoints after 50, 60, 70, 80, 90 and 99 updates, the last has the highest accuracy on 787 validation examples
(75.9\%, against 50.8\% without the adapter), and so we select this checkpoint.

\subsection{Procedural Graph Evolution}
\label{app:pg-evolution}

For the \emph{PG, evolved} baseline, we follow the online evolution procedure of \citet{lu2026procedural}
(Algorithm~1), starting from our procedure graph and running five rounds. In each round, the agent executes a batch of
training cases, and a DS4 Flash refiner rewrites the graph using the resulting trajectories and scores, without access to gold answers. The proposed graph is retained if its validation score is at least that of the current graph;
ties are accepted, following the original method.

\paragraph{Refinement and retries.} The refiner is capped at 16,384 output tokens. If its reply cannot be parsed or
applied to the graph, it is retried once with the error messages fed back, as the reimplementation allows. We add
one option: if the refiner proposes a graph identical to the current graph or to one previously rejected, it is asked
once more to propose different edits.

\paragraph{Defect tracing.} Each round uses 50 training cases. Validation uses 100 fixed cases from the validation
worlds, with the score defined as the mean of root-cause and entity accuracy.
The proposed updates in rounds 1 and 4 were accepted.

\paragraph{Customer service.} For $\tau^2$-bench, each round uses 14 of the 56 training tasks, with one trial per
task. Validation uses the other 18 tasks from the benchmark's training split, with three trials per task, and is
scored by mean reward. Only the update in round 4 was accepted, on a tie.

\end{document}